\documentclass[10pt,twocolumn,letterpaper]{article}
\usepackage[pagenumbers]{cvpr}
\usepackage{graphicx}

\definecolor{linkblue}{rgb}{0.21,0.49,0.74}
\usepackage{bm}
\usepackage{tabularx}
\usepackage{balance}
\usepackage[ruled]{algorithm}
\usepackage{algpseudocode}
\usepackage[pagebackref,breaklinks,colorlinks,allcolors=linkblue]{hyperref}

\title{From World Dynamics to Task Progress: Task-State World Models for Embodied Decision-Making}

\author{%
  Peng-zhe Mao\textsuperscript{1}\quad
  Yu-Wei Zhan\textsuperscript{2}\quad
  Qihe Pan\textsuperscript{2}\quad
  Xiao-Qian Liu\textsuperscript{1}\\
  Zhen-Duo Chen\textsuperscript{1}\quad
  Xin Luo\textsuperscript{1}\quad
  Wenzheng Chen\textsuperscript{3}\quad
  Xin-Shun Xu\textsuperscript{1}\\[4pt]
  {\normalsize\textsuperscript{1}{\textcolor{black}{Shandong University}}}\quad
  {\normalsize\textsuperscript{2}{\textcolor{black}{Zhejiang University of Technology}}}\quad
  {\normalsize\textsuperscript{3}{\textcolor{black}{Peking University}}}\\[4pt]
  {\normalsize\href{https://zipmunk.github.io/w2p/}{W2P Project Page}}%
}

\begin{document}
\maketitle
\begin{abstract}
Long-horizon embodied tasks require effective action selection and reliable task-completion assessment. Existing methods based on multimodal large language models (MLLMs) make decisions from instructions and interaction histories, but typically lack explicit modeling of task-progress dynamics, limiting reliable completion assessment and termination. 
Environment-centric world models predict environmental changes, yet environmental dynamics are not equivalent to task progress, and such predictions alone are insufficient to determine task completion.
To this end, we propose World Dynamics to Task Progress (W2P), a task-state-driven framework for reliable embodied decision-making. We formulate task progress as an instruction-conditioned latent dynamical process driven by observations and executed actions. A Task-State World Model maintains an evolving task state and predicts subsequent states conditioned on actions, providing temporal evidence for completion assessment and action selection. To combine this evidence with current scene semantics, we introduce a Dual-Evidence Decision Fusion module that injects task-state evidence into MLLM representations and fuses the two sources using differentiated strategies for termination decisions and candidate action selection. We further introduce Trajectory-Guided Curriculum Learning, which first learns from successful and never-complete trajectories, then emphasizes missed stopping opportunities, and finally jointly optimizes action selection and decision fusion. Experiments demonstrate state-of-the-art performance on CVDN, R2R, REVERIE, and ScanQA, as well as generalization gains on EmbodiedBench and VSI-Bench.
\end{abstract}
\section{Introduction}
Long-horizon embodied tasks require an agent to track task progress throughout the interaction. At each step, the agent must determine whether the current state satisfies the task requirements and, if not, select an action that further advances the task toward completion. Completion assessment is therefore an integral part of embodied decision-making rather than a post-hoc evaluation. However, both agents based on multimodal large language models (MLLMs) and environment-centric world models face limitations in explicitly tracking task progress.

\begin{figure}[t]
    \centering
    \includegraphics[width=\linewidth]{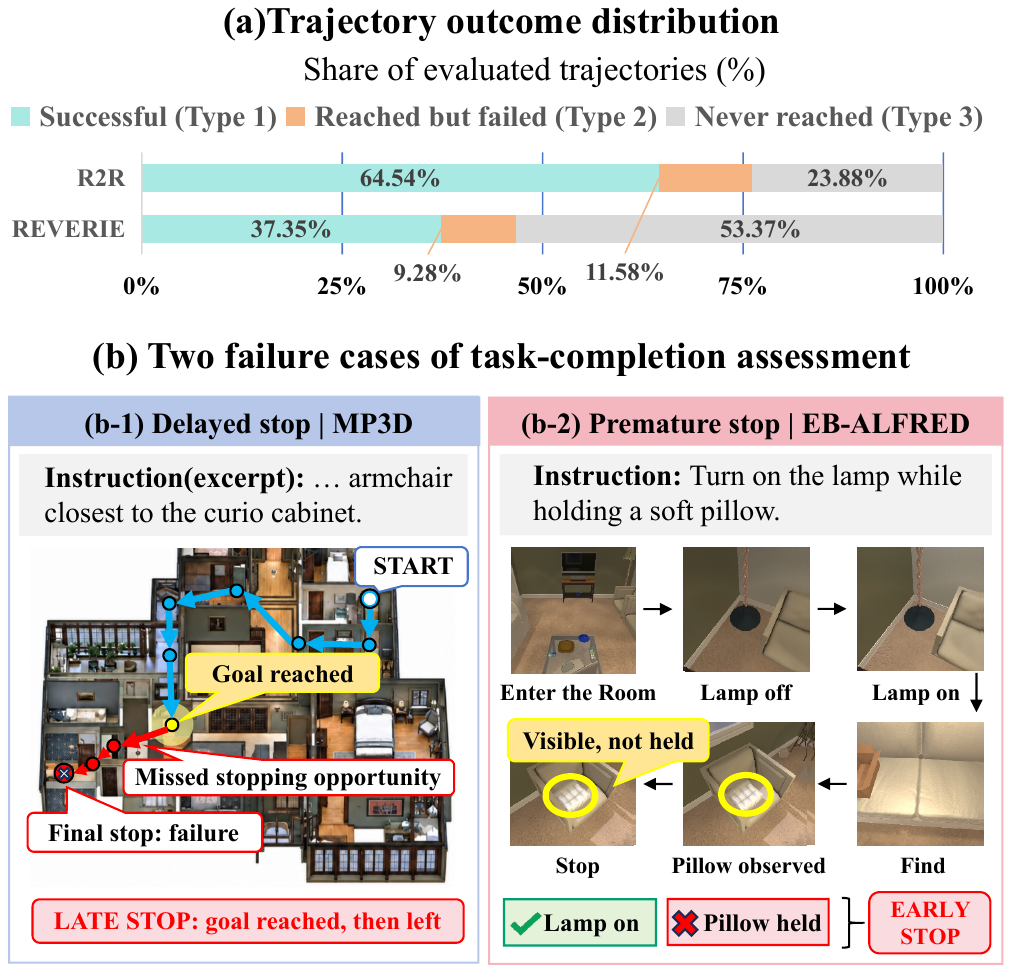}
    \caption[Stopping failures in embodied tasks.]{
        Stopping failures in embodied tasks.
        (a) BEEA\protect\footnotemark{} trajectory outcomes on R2R and REVERIE:
        success, failure after reaching the goal region,
        and failure to reach it.
        (b) Two failure cases\protect\footnotemark[\value{footnote}].
        (b-1) Delayed stopping in MP3D: the agent reaches the goal region
        but leaves before stopping.
        (b-2) Premature stopping in EB-ALFRED: the agent turns on the lamp
        but mistakes seeing the pillow for holding it.
    }
    \label{fig:stopping_analysis}
\end{figure}
\footnotetext{Results in panels were obtained using the model in BEEA~\cite{gao2025beea}.}

Recent MLLM-based approaches to embodied decision making have demonstrated strong capabilities in instruction following, visual reasoning, and cross-scene generalization. However, these methods mostly encode task progress implicitly in the generated vision-language token sequence. As the interaction unfolds, newly observed evidence may interfere with previously acquired task information, causing the agent to lose track of satisfied task requirements or continue acting after reaching the target. As shown in Fig.~\ref{fig:stopping_analysis}(a), our analysis of embodied navigation trajectories from R2R and REVERIE reveals that approximately 11.6\% and 9.3\% of trajectories, respectively, reach the target region but subsequently move away and fail to complete the task. Fig.~\ref{fig:stopping_analysis}(b-1) presents a representative example. These observations suggest that implicit token representations alone are insufficient for reliably tracking task progress and determining the appropriate termination time.

World models provide a tool for predicting future environmental states and evaluating candidate actions by modeling the environment and its dynamics. However, environmental changes do not necessarily correspond to progress toward the task objective. An agent may observe a new scene or move to a different location without becoming closer to task completion. In Fig.~\ref{fig:stopping_analysis}(b-2), observing a pillow only indicates that the target object is visible. It does not necessarily imply that the agent has satisfied the required distance, spatial relation, or subsequent interaction. Conventional environment-centric world models primarily predict environmental evolution, but do not explicitly represent what has been accomplished with respect to the task. Consequently, they cannot directly support reliable task-completion assessment or termination decisions.

To bridge the gap between environmental dynamics and task progress, we formulate task progress as a latent dynamical process jointly driven by the task instruction, observations, and executed actions, termed \textbf{task state dynamics}. Unlike an environmental state, which describes scene properties and their evolution, a task state captures which requirements have been satisfied under the instruction, which remain unresolved, and how their status evolves throughout the interaction. Because the task state depends on both the task objective and the interaction history, the same environment state may correspond to different task-progress levels. Explicitly modeling task state dynamics enables the agent to estimate task completion and remaining objectives from continuously accumulated task-relevant evidence.

Motivated by the above analysis, we propose a task-state-driven framework, \textbf{W}orld Dynamics to Task \textbf{P}rogress (\textbf{W2P}), for reliable embodied decision-making. The framework consists of two core modules. To maintain the task progress and completion status throughout the interaction, we introduce a Task-State World Model, which takes task-relevant environmental evidence, the historical task state, and the executed action as inputs to predict the evolution of the task state. To incorporate task-completion evidence from the Task-State World Model into the MLLM and reconcile it with the MLLM’s current scene interpretation, we introduce a Dual-Evidence Decision Fusion module. The module injects task-state evidence into the MLLM representation and further fuses the two sources at the decision level. To ensure stable optimization, we adopt a three-stage progressive training strategy. We first learn task-conditioned evidence, then train the Task-State World Model to infer task-state transitions, and finally optimize the Dual-Evidence Decision Fusion module for joint task-completion assessment and action selection. 

Our main contributions are summarized as follows:
\begin{itemize}
\item We formulate task-state dynamics and develop a Task-State World Model that models task completion as a dynamic process jointly driven by the task instruction, observations, and actions.
\item We introduce a Dual-Evidence Decision Fusion mechanism that fuses temporally grounded task-progress evidence from the Task-State World Model and current scene-level semantic evidence from the MLLM, with differentiated fusion strategies for termination decisions and candidate action selection.
\item We devise a three-stage progressive training strategy that sequentially optimizes task-conditioned evidence, task-state dynamics, and dual-evidence decision fusion.
\item We achieve state-of-the-art performance across four benchmarks, including CVDN, R2R, REVERIE, and ScanQA. We further validate the effectiveness and generalizability of our framework on EmbodiedBench and VSI-Bench.
\end{itemize}

\section{Related Work}
\label{sec:formatting}

\subsection{Embodied Task Execution}
\label{sec:rw_embodied_execution}

Embodied task execution requires agents to ground language instructions in observations and carry out actions that satisfy the specified goals. 
\begin{figure*}[t]
    \centering
    \includegraphics[width=\textwidth]{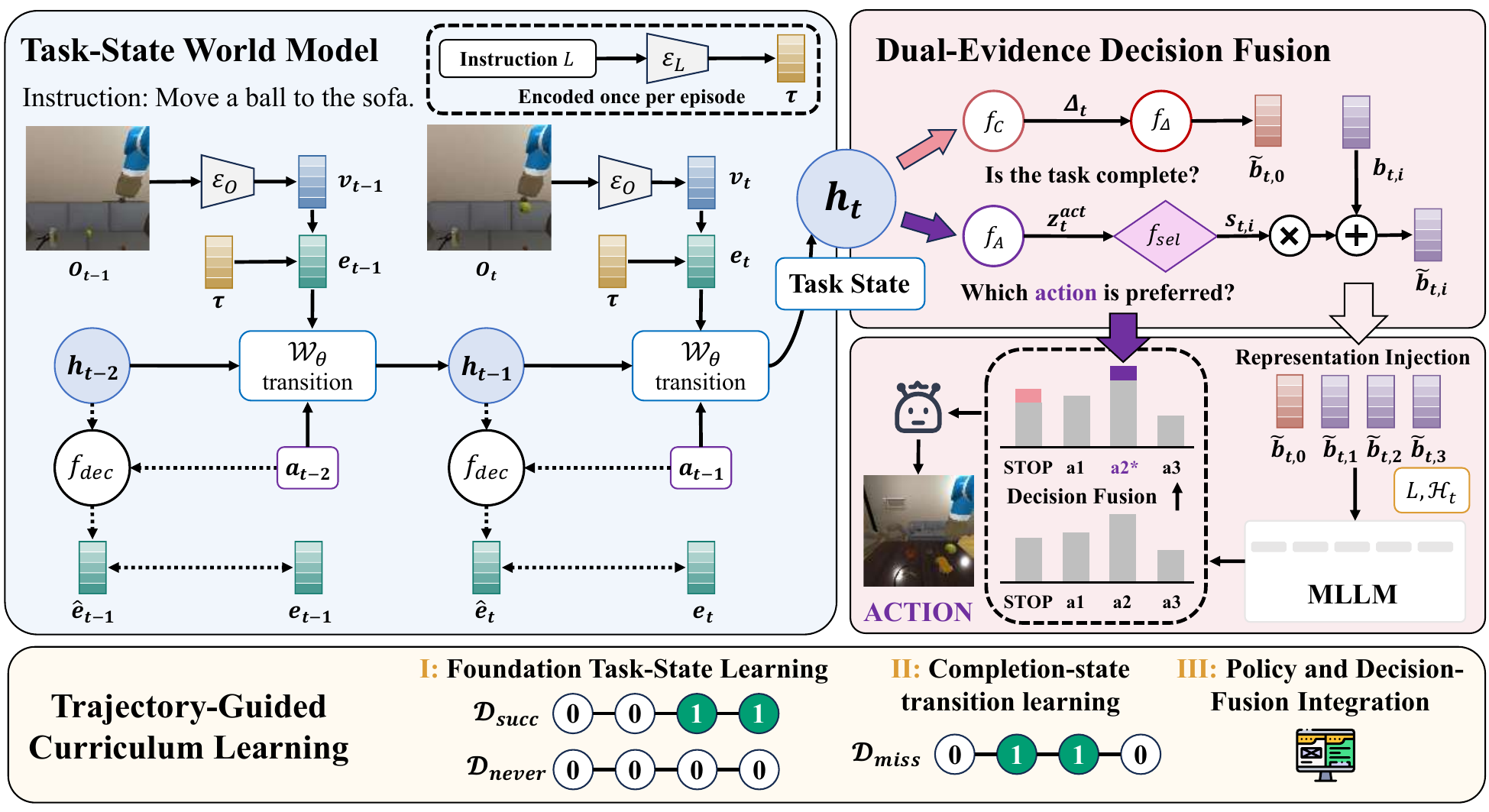}
    \caption{Overview of World Dynamics to Task Progress (W2P).
    Top-left (light-blue panel): Task-State World Model (TSWM) captures task-progress dynamics and predicts subsequent task state conditioned on actions.
    Top-right (light-pink panel): Dual-Evidence Decision Fusion (DEDF) combines task-state evidence
    with MLLM reasoning through representation injection and decision fusion.
    Bottom (light-beige panel): Trajectory-Guided Curriculum Learning (TGCL) proceeds through
    foundation task-state learning, completion-state transition learning,
    and policy and decision-fusion integration.}
    \label{fig:framework}
\end{figure*}
General embodied multimodal language models integrate language instructions and visual observations to support scene understanding, task planning, and action generation~\cite{driess2023palme,mu2023embodiedgpt,huang2024leo,szot2025gea,zheng2024navillm}. Vision-language-action models, in contrast, focus on directly mapping multimodal inputs to executable robot commands~\cite{zitkovich2023rt2,kim2025openvla,zawalski2025ecot}. While these approaches have improved embodied decision-making, they primarily select actions based on the current observation, leaving task progress and completion status implicitly encoded in the model representations.

As research moves beyond action generation toward reliable task execution, recent studies have increasingly focused on modeling execution outcomes and task progress. One line of work leverages environmental feedback and failure recovery mechanisms to revise plans and generate subsequent actions after detecting execution deviations~\cite{huang2023innermonologue,farag2025conditional,byrd2026constrained}. However, these methods are inherently reactive and do not maintain an explicit representation of task progress before deviations occur. Another line employs video question answering to determine whether a task has been successfully completed~\cite{sermanet2024robovqa}, or learns visual reward models to estimate task completion and progress~\cite{lee2026roboreward,liang2026robometer}. They reduce task completion to a single scalar score, failing to distinguish temporary goal attainment from true completion or support online stop-or-continue decisions. To address this gap, we introduce W2P, which models task progress as a dynamical process. Conditioned on task instructions, observations, and executed actions, W2P maintains an evolving task state that supports both action selection and online stop-or-continue decisions.


\subsection{Environment-centric World Models for Embodied Decision Making}
\label{sec:rw_world_models}
Environment-centric world models learn environmental dynamics and provide predictive latent states for embodied planning and control. Methods such as PlaNet and TD-MPC2 use learned latent dynamics to evaluate candidate action sequences and select actions through planning~\cite{watter2015e2c,hafner2019planet,hansen2022tdmpc,hansen2024tdmpc2}. The Dreamer family instead learns policies from imagined trajectories, allowing agents to improve their behavior through predictions in a compact latent space~\cite{hafner2020dreamer,hafner2021dreamerv2,hafner2025dreamer}. Together, these works establish world modeling as a framework for connecting observations, action consequences, and long-horizon behavior.

Recent studies augment this paradigm with semantic knowledge from MLLMs to support language-conditioned planning and decision-making. Representation methods align pretrained semantic representations with latent world-model states, allowing task information to guide policy learning during imagined rollouts~\cite{mazzaglia2024genrl,wang2025founder,zhan2026modularagent}. BEEA~\cite{gao2025beea} further introduces dynamic communication slots for information exchange between an MLLM and a recurrent world model, combining multimodal semantic understanding with temporal state modeling for embodied decision-making. Despite these advances, existing methods primarily focus on predicting and controlling environmental dynamics. Since environmental evolution does not necessarily imply task progress, they lack an explicit mechanism for tracking task completion and reliably determining when to terminate execution.
\section{Methodology}
\label{sec:methodology}

We propose World Dynamics to Task Progress (W2P), a task-aware MLLM-world-model framework for embodied tasks. As illustrated in Fig.~\ref{fig:framework}, our framework comprises two core components: the Task-State World Model module that models task-progress dynamics, and the Dual-Evidence Decision Fusion module that integrates task-state evidence with the MLLM's reasoning. We further introduce Trajectory-Guided Curriculum Learning, a progressive strategy that exposes the model to basic completion patterns and challenging completion-state transitions.


\subsection{Task-State World Model}
\label{sec:task_state_world_model}

Conventional world models primarily model the evolution of the environment by predicting future observations, latent physical states, or action-conditioned dynamics. 
However, a physically plausible transition may change the scene without advancing the task objective or satisfying its completion conditions.  Consequently, an agent may lack an explicit representation of which task requirements have been fulfilled and which remain unsatisfied. 
To bridge this gap, we introduce a Task-State World Model that models task-progress dynamics in a latent state.

Given a task instruction $L$, an observation sequence $\{\boldsymbol{o}_t\}_{t=1}^{T}$, and an executed action sequence $\{\boldsymbol{a}_t\}_{t=1}^{T-1}$, the model maintains a latent task state $\boldsymbol{h}_t$ at each step. Here, $T$ is the number of valid time steps in the trajectory. 

\textbf{Environment Evidence Construction.}\quad The current observation may contain visual information that is irrelevant to the task. Instead of directly treating the observation feature as the environmental state, we use the task instruction to identify and organize the task-relevant evidence in the observation. Specifically, the instruction encoder first maps the task instruction to a task representation:
\begin{equation}
\boldsymbol{\tau}
=
\mathcal{E}_{L}(L),
\label{eq:task_representation}
\end{equation}
where $\boldsymbol{\tau}$ provides the semantic context and target description for subsequent reasoning.

At step $t$, the current observation is encoded as $\boldsymbol{v}_{t}
=
\mathcal{E}_{O}(o_t).
$
We then fuse the task and observation representations to
obtain task-conditioned environmental evidence:
\begin{equation}
\boldsymbol{e}_{t}
=
\mathcal{F}_{\mathrm{obs}}
\left(
\boldsymbol{\tau},
\boldsymbol{v}_{t}
\right).
\label{eq:task_conditioned_evidence}
\end{equation}
Here, $\boldsymbol{e}_{t}$ summarizes the task-relevant information contained in the current observation. 
In our implementation, $\mathcal{F}_{\mathrm{obs}}$ adds the language embedding $\boldsymbol{\tau}$, scaled by a positive learnable coefficient, to the visual embedding $\boldsymbol{v}_t$.

\textbf{Instruction-Conditioned Task-State Transition.} 
The environmental evidence $\boldsymbol{e}_{t}$ only describes the task-relevant information in the current observation. 
Tracking task progress requires combining this evidence with the previous task state and executed action. 
We therefore use an instruction-conditioned transition module to maintain and update a latent task state throughout the interaction.

After executing the action $\boldsymbol{a}_{t-1}$, the current task state is then predicted as:
\begin{equation}
\boldsymbol{h}_{t}
=
\mathcal{W}_{\theta}
\left(
\boldsymbol{h}_{t-1},
\boldsymbol{a}_{t-1},
\boldsymbol{e}_{t}
\right),
\label{eq:task_state_transition}
\end{equation}
where $\boldsymbol{h}_{t-1}$ denotes the task state accumulated from previous interactions, and $\mathcal{W}_{\theta}$ is the task-state transition function. 
$\boldsymbol{h}_{t}$ captures both the current task-relevant situation and progress made through previous actions. 
The same visual evidence may therefore correspond to different task states depending on the preceding action and interaction history. 

\textbf{Dual Task-State Querying.}\quad
The task state \(\boldsymbol{h}_{t}\) provides a unified representation of the current task progress. Task completion assessment focuses on whether the goal conditions are satisfied, whereas subsequent action selection focuses on which action can further advance the task. We therefore introduce two queries that read the same task state.

The first is the \textbf{completion query}, which determines whether the task has been fulfilled:
\begin{equation}
\left[
g_{t}^{A}, g_{t}^{S}
\right]
=
f_{C}
\left(
\boldsymbol{h}_{t}
\right),
\label{eq:completion_query}
\end{equation}
where \(f_C\) is the completion prediction function, and \(g_t^{A}\) and \(g_t^{S}\) denote its continue and stop logits, respectively. Applying softmax to these logits gives the corresponding decision probabilities:
$\left(p_{t}^{\mathrm{cont}},p_{t}^{\mathrm{stop}}\right)
=
\operatorname{Softmax}\!\left([g_{t}^{A},g_{t}^{S}]\right)$.
A high value of $p_{t}^{\mathrm{cont}}$ reflects the preference for further interaction, whereas $p_{t}^{\mathrm{stop}}$ indicates that the current task state is considered complete for termination.

In parallel, the current task state is transformed into an \textbf{action query} through an MLP $f_{\mathrm{A}}$:
\begin{equation}
\boldsymbol{z}_{t}^{\mathrm{act}}
=
f_{\mathrm{A}}
\left(
\boldsymbol{h}_{t}
\right).
\label{eq:action_representation}
\end{equation}
Let $\mathcal{M}_{t}=\{\boldsymbol{a}_{t}^{i}\}_{i=1}^{N_t}$ denote the set of non-STOP candidate actions at time step $t$. Here, \(\boldsymbol{a}_t^i\) represents the \(i\)-th candidate action, and \(N_t\) is the number of such candidates. The action-selection function $f_{\mathrm{sel}}$ evaluates the compatibility between the action query and each candidate, producing the corresponding logit:
\begin{equation}
s_{t,i}
=
f_{\mathrm{sel}}
\left(
\boldsymbol{z}_{t}^{\mathrm{act}},
\boldsymbol{a}_{t}^{i}
\right),
\qquad
\boldsymbol{a}_{t}^{i}\in\mathcal{M}_{t}.
\label{eq:action_logit}
\end{equation}
$s_{t,i}$ measures how suitable candidate action $\boldsymbol{a}_{t}^{i}$ is for advancing the task under the current task state. The logits are normalized over the available candidate actions to obtain the world model's selection probabilities:
\begin{equation}
p_{\mathrm{wm}}
\left(
\boldsymbol{a}_{t}^{i}
\mid
\boldsymbol{h}_{t},\mathcal{M}_{t}
\right)
=
\frac{\exp(s_{t,i})}
{\sum_{j=1}^{N_t}\exp(s_{t,j})}.
\label{eq:action_probability}
\end{equation}

The two queries share the same latent task state and determine whether to stop and how to continue, respectively.

\subsection{Dual-Evidence Decision Fusion}
\label{sec:dedf}

The task-state world model captures the dynamics of task progress and provides completion and action evidence. MLLMs provide complementary multimodal context from the instruction, observations, and interaction history, but their action decisions do not directly incorporate this task-progress evidence.
To this end, we introduce Dual-Evidence Decision Fusion (DEDF), which integrates this evidence with MLLM reasoning at the representation and decision levels. 


\textbf{Representation-Level Evidence Injection.}\quad
We first inject task-state world model evidence into the representations of STOP and candidate actions before feeding them into the MLLM. This allows the MLLM to reason about the task progress maintained by the task-state world model.

For the STOP candidate, we use the relative preference between stopping and continuing. 
We define their logit margin as $\Delta_t=g_t^{S}-g_t^{A}$, where $\Delta_t>0$ indicates a preference for stopping and $\Delta_t<0$ indicates a preference for continuing. We then construct the STOP token as: 
\begin{equation}
\widetilde{\mathbf{b}}_{t,0}
=
f_{\Delta}(\Delta_t)
,
\label{eq:stop_representation}
\end{equation}
where $f_{\Delta}$ is the projection into the MLLM space. 

For each non-STOP candidate, we use the action query \(\boldsymbol{z}_t^{\mathrm{act}}\) and compatibility logit \(s_{t,i}\) defined in Sec.~\ref{sec:task_state_world_model}.
Given the original candidate representation $\mathbf{b}_{t,i}$, we inject the task-state world model's action evidence as:
\begin{equation}
\widetilde{\mathbf{b}}_{t,i}
=
\mathbf{b}_{t,i}
+
\alpha \tanh(s_{t,i})\boldsymbol{z}_{t}^{\mathrm{act}},
\qquad
\boldsymbol{a}_t^i\in\mathcal{M}_t,
\label{eq:movement_representation}
\end{equation}
where $\alpha$ controls the strength of representation-level injection. We apply $\tanh(\cdot)$ to bound the injection coefficient, ensuring a controlled injection magnitude. Since $s_{t,i}$ is candidate-specific, the injection strength depends on each candidate's similarity to the predicted action.

After representation-level evidence injection, the enhanced STOP and candidate-action representations are processed by the MLLM together with the instruction $L$ and interaction history $\mathcal{H}_t$. The MLLM then produces a score for each valid decision:
\begin{equation}
\ell_t^{L}
=
F_{\mathrm{MLLM}}
\left(
L,\mathcal{H}_t,
\left\{\widetilde{\mathbf b}_{t,i}\right\}_{i=0}^{N_t}
\right),
\label{eq:mllm_logits}
\end{equation}
Here, $\ell_t^{L}$ contains the decision logits for the candidate set $\mathcal{A}_t=\{a_t^i\}_{i=0}^{N_t}$, where $a_t^0$ denotes STOP and $\ell_{t,i}^{L}$ corresponds to candidate action $a_t^i$. These logits combine the MLLM's instruction-conditioned reasoning with task-progress evidence from the world model at the representation level.

\textbf{Decision-Level Evidence Fusion.}\quad
The MLLM logits reflect the contextual compatibility of each decision after reasoning over the instruction, interaction history, and injected task-state evidence. 
To preserve an explicit task-progress signal in the final decision, we further fuse these contextual logits with the completion and candidate-action evidence produced by the task-state world model. 

The completion evidence is directly given by the logit margin defined in
Eq.~\eqref{eq:stop_representation}:
$
\Delta_t=g_t^{S}-g_t^{A},
\label{eq:completion_evidence}
$
where $\Delta_t>0$ indicates that the world model favors termination, whereas $\Delta_t<0$ indicates a preference for continued interaction.

For the valid non-STOP candidate set $\mathcal{M}_t$, let
$\hat{\imath}_t^{(1)}$ and $\hat{\imath}_t^{(2)}$ denote the indices of the
most and second-most probable candidate actions under the task-state world model.


When at least two valid non-STOP candidates are available, we define the
candidate preference gap as:
\begin{equation}
r_t
=
p_{\mathrm{wm}}
\left(
\boldsymbol{a}_t^{\hat{\imath}_t^{(1)}}
\mid
\boldsymbol{h}_t,\mathcal{M}_t
\right)
-
p_{\mathrm{wm}}
\left(
\boldsymbol{a}_t^{\hat{\imath}_t^{(2)}}
\mid
\boldsymbol{h}_t,\mathcal{M}_t
\right).
\label{eq:action_preference_gap}
\end{equation}
A larger $r_t$ indicates that the task-state world model more decisively
prefers $\boldsymbol{a}_t^{\hat{\imath}_t^{(1)}}$. If only one valid non-STOP
candidate is available, we set $r_t=1$. When $\mathcal{M}_t$ is empty, the
continuation-action correction is omitted.

The final decision logits are obtained by combining the MLLM logits with this task-state evidence:
\begin{equation}
\begin{aligned}
\ell_{t,0}
&=
\ell_{t,0}^{L}
+
\lambda_{\mathrm{stop}}\Delta_t,\\
\ell_{t,i}
&=
\ell_{t,i}^{L}
+
\mathbb{I}[i=\hat{\imath}_t^{(1)}]\lambda_{\mathrm{act}}r_t,
\qquad
i=1,...,N_t,
\end{aligned}
\label{eq:evidence_fusion}
\end{equation}
where $\ell_{t,0}^{L}$ and $\ell_{t,i}^{L}$ denote the MLLM logits for the
STOP option and candidate action $i$, respectively. The coefficients
$\lambda_{\mathrm{stop}}$ and $\lambda_{\mathrm{act}}$ control the strengths
of the completion and action evidence. We parameterize the fusion weights as
$\lambda_{\mathrm{stop}}=\operatorname{softplus}(\theta_{\mathrm{stop}})$
and $\lambda_{\mathrm{act}}=\operatorname{softplus}(\theta_{\mathrm{act}})$,
where $\theta_{\mathrm{stop}}$ and $\theta_{\mathrm{act}}$ are learnable
scalars controlling the STOP and action fusion strengths, respectively.
The softplus function ensures nonnegative fusion weights.

After masking invalid candidates, we apply a softmax over the fused logits of the STOP option and all valid non-STOP actions. 
The action with the highest probability is selected for execution.

\subsection{Trajectory-Guided Curriculum Learning}
\label{sec:tgcl}

We train W2P through a three-stage curriculum. We first collect interaction trajectories by rolling out the baseline policy on the training split and assign each valid step a binary completion label $y_t\in\{0,1\}$. 
The successful set $\mathcal{D}_{\mathrm{succ}}$ contains trajectories that reach a completed state at termination. The never-complete set $\mathcal{D}_{\mathrm{never}}$ contains trajectories without any completed state. The missed-opportunity set $\mathcal{D}_{\mathrm{miss}}$ contains trajectories that reach a completed state at an intermediate step but do not terminate successfully. We preserve the temporal order of observations, completion labels, and executed actions for all trajectories.

\textbf{Stage I: Foundation Task-State Learning.}\quad
We first train the task-state world model using successful and never-complete trajectories, $\mathcal{D}_{\mathrm{succ}}$ and $\mathcal{D}_{\mathrm{never}}$. 
We unroll each trajectory in temporal order and jointly supervise task completion and next-step environmental evidence prediction:
\begin{equation}
\begin{aligned}
\mathcal{L}_{\mathrm{I}}
&=
\underbrace{
\mathbb{E}_{\mathcal{T}}
\left[
\frac{1}{T}
\sum_{t=1}^{T}
\operatorname{BCE}
\left(
p_t^{\mathrm{stop}},y_t
\right)
\right]
}_{\text{task-completion supervision}} \\
&+
\underbrace{
\mathbb{E}_{\mathcal{T}}
\left[
\frac{1}{T-1}
\sum_{t=1}^{T-1}
\left(
1-
\cos
\left(
\widehat{\boldsymbol{e}}_{t+1},
\boldsymbol{e}_{t+1}
\right)
\right)
\right]
}_{\text{environment evidence reconstruction}} .
\end{aligned}
\label{eq:stage1_loss}
\end{equation}
Here, $\operatorname{BCE}$ denotes binary cross-entropy, and
$\mathbb{E}_{\mathcal{T}}$ denotes the expectation over trajectories $\mathcal{T}$ sampled under the current curriculum.
The reconstruction decoder $f_{\mathrm{dec}}$ predicts the next-step environmental evidence as $\hat{\boldsymbol{e}}_{t+1} =f_{\mathrm{dec}}(\boldsymbol{h}_t,\boldsymbol{a}_t)$ from the current task state and executed action. The first term trains the model to assess task completion at each step. The second term encourages the task state to retain information needed to predict the environmental evidence after the current action. The MLLM and observation encoder remain frozen during this stage, while the task-state transition model, completion query, and reconstruction decoder are optimized.

\textbf{Stage II: Completion-State Transition Learning.}\quad
Stage II initializes the task-state world model from Stage I and focuses on the more challenging missed-opportunity trajectories $\mathcal{D}_{\mathrm{miss}}$. 
These trajectories expose the dynamics of task progress as completion is achieved and subsequently lost. 
The model must therefore distinguish completed from incomplete task states and capture the transitions between them. 
We sample trajectories from $\mathcal{D}_{\mathrm{miss}}$, $\mathcal{D}_{\mathrm{succ}}$, and $\mathcal{D}_{\mathrm{never}}$ using heuristically chosen proportions of \(0.6\), \(0.2\), and \(0.2\), respectively, and continue optimizing the objective in Eq.~\eqref{eq:stage1_loss} over complete trajectories.

\textbf{Stage III: Policy and Decision-Fusion Integration.}\quad
We freeze the task-state transition model, then train the action query and the final decision head. 
We optimize two complementary decision objectives over the same decision set. The first supervises the final MLLM-based fused decision distribution, while the second supervises the task-state world model's decision distribution. Let \(a_t^\star\) denote the teacher action at step \(t\). The overall objective is:
\begin{equation}
\begin{aligned}
\mathcal{L}_{\mathrm{III}}
&=
\underbrace{
-\mathbb{E}_{t:\,a_t^\star\in\mathcal{A}_t}
\left[
\log
\frac{
\exp(\ell_{t,a_t^\star})
}{
\sum_{i=0}^{N_t}\exp(\ell_{t,i})
}
\right]
}_{\text{MLLM decision loss}} \\
&
\underbrace{
-\mathbb{E}_{t}
\left[
\log
p_{\mathrm{wm}}
\left(
\boldsymbol{a}_{t}^{\star}
\mid
\boldsymbol{h}_{t},\mathcal{M}_{t}
\right)
\right]
}_{\text{World Model decision loss}} +\mathcal{L}_{\mathrm{aux}} .
\end{aligned}
\label{eq:stage3_loss}
\end{equation}
\(\mathbb{E}_t\) averages over steps satisfying the teacher-action condition, and \(\ell_{t,a_t^\star}\) is the final fused logit for the teacher action. The first term supervises the fused decision over STOP and all valid continuation actions. The second term trains the action query to favor the teacher's continuation action among valid non-STOP candidates. The auxiliary loss \(\mathcal{L}_{\mathrm{aux}}\) includes object-grounding and text-generation losses.
\section{Experiments}
\label{sec:experiments}

\subsection{Experimental Setup}
\label{sec:exp_setup}

\textbf{Datasets.}\quad
Following~\cite{han2024roomtour3d,zheng2024navillm,gao2025beea}, we evaluate our multitask framework on three vision-language navigation datasets (CVDN, R2R, and REVERIE) and one 3D question-answering dataset (ScanQA).
Each dataset provides separate training and validation splits.
We further evaluate W2P on EmbodiedBench and VSI-Bench to assess generalization to embodied execution and visual-spatial reasoning, respectively.

\begin{itemize}
    \item \textbf{CVDN}~\cite{thomason2020cvdn} evaluates dialogue-guided navigation, where agents use dialogue history to navigate toward target objects. It contains 2,050 human-human navigation dialogues across 83 house scans.

    \item \textbf{R2R}~\cite{anderson2018vln} evaluates navigation along routes described by natural-language instructions. It pairs 7,189 navigation paths with 21,567 natural-language instructions.

    \item \textbf{REVERIE}~\cite{qi2020reverie} combines navigation with remote object grounding. It provides 21,702 instructions referring to 4,140 target objects across 86 buildings.

    \item \textbf{ScanQA}~\cite{azuma2022scanqa} addresses question answering grounded in 3D indoor scenes. It contains 41,363 questions with annotated answers grounded in 800 ScanNet scenes.

    \item \textbf{VSI-Bench}~\cite{yang2024think} evaluates spatial perception and reasoning from indoor-scene videos. It contains over 5,000 question-answer pairs from 288 videos.

    \item \textbf{EmbodiedBench}~\cite{yang2025embodiedbench} evaluates vision-driven agents on household planning, navigation, and manipulation tasks. It comprises 1,128 tasks across EB-ALFRED, EB-Habitat, EB-Navigation, and EB-Manipulation.
\end{itemize}

\textbf{Evaluation Metrics.}\quad
CVDN is evaluated using \textbf{Goal Progress (GP)}, the reduction in shortest-path distance to the goal in meters.
For R2R and REVERIE, we report \textbf{Success weighted by Path Length (SPL)}, which weights successful episodes by the reference-to-executed path length ratio, capped at 1.
ScanQA uses \textbf{Exact Match (EM)}, the percentage of predictions exactly matching a reference answer.
We follow official evaluation protocols for EmbodiedBench and VSI-Bench.

\textbf{Baselines.}\quad
We compare with specialized methods, including HAMT~\cite{chen2021hamt}, DUET~\cite{chen2022duet}, VLN-PETL~\cite{qiao2023vlnpetl}, and 3D-LLM~\cite{hong20233dllm}, as well as generalist models NaviLLM~\cite{zheng2024navillm} and BEEA~\cite{gao2025beea}.
BEEA is our primary baseline because it is the most closely related generalist framework, combining an MLLM with a world model for embodied decision-making.
To assess generalization on EmbodiedBench~\cite{yang2025embodiedbench} and VSI-Bench~\cite{yang2024think}, we adopt InternVL2.5-8B~\cite{chen2024internvl25} as W2P's backbone and compare against the original model and its BEEA-enhanced counterpart.

\begin{table}[t]
    \centering
    \footnotesize
    \caption{Multi-Task Evaluation results.}
    \label{tab:exp_navigation_qa}
    \setlength{\tabcolsep}{2pt}
    \renewcommand{\arraystretch}{1.1}
    \begin{tabular*}{\columnwidth}{@{\hspace{4pt}\extracolsep{\fill}}lccccc@{\hspace{4pt}}}
        \toprule
        \textbf{Method} & \textbf{Year} & \textbf{CVDN}
        & \textbf{R2R} & \textbf{REVERIE} & \textbf{ScanQA} \\
        & & GP & SPL & SPL & EM \\
        \midrule
        \multicolumn{6}{@{\hspace{4pt}}l}{\textit{Specialized Models}} \\
        HAMT~\cite{chen2021hamt}
        & 2021 & 5.13 & 61 & 30.20 & -- \\
        DUET~\cite{chen2022duet}
        & 2022 & -- & 60 & 33.73 & -- \\
        VLN-PETL~\cite{qiao2023vlnpetl}
        & 2023 & 5.69 & 60 & 27.67 & -- \\
        Meta-Explore~\cite{hwang2023metaexplore}
        & 2023 & -- & \underline{62} & 34.03 & -- \\
        VLN-SIG~\cite{li2023vlnsig}
        & 2023 & 5.52 & \underline{62} & -- & -- \\
        3D-LLM~\cite{hong20233dllm}
        & 2023 & -- & -- & -- & 20.5 \\
        ENP-DUET~\cite{liu2024enp}
        & 2024 & -- & 60 & 33.78 & -- \\
        DUET-Imagine~\cite{perincherry2025imagine}
        & 2025 & -- & 60.48 & 33.76 & -- \\
        \midrule
        \multicolumn{6}{@{\hspace{4pt}}l}{\textit{Generalist Models}} \\
        NaviLLM~\cite{zheng2024navillm}
        & 2024 & 6.16 & 59 & 35.68 & 23.00 \\
        BEEA~\cite{gao2025beea}
        & 2025 & \underline{6.30} & 60
        & \underline{37.28} & \underline{23.14} \\
        \textbf{W2P}
        &  & \textbf{6.59} & \textbf{63}
        & \textbf{37.81} & \textbf{23.44} \\
        \bottomrule
    \end{tabular*}
\end{table}

\textbf{Implementation Details.}\quad
We train our framework following the three-stage learning schedule (in Sec.~\ref{sec:tgcl}).
We use pre-extracted EVA02-CLIP features~\cite{sun2023evaclip} as observations.
Stages~I and II each sample 12,000 complete trajectories per epoch, with gradient accumulation over four batches.
In Stage~III, we use a learning rate of $3\times10^{-5}$ and gradient accumulation over eight batches.
All experiments use 8 NVIDIA A100 GPUs.
Further training details and hyperparameters are provided in the supplementary material.

\subsection{Multi-Task Evaluation}
\label{sec:exp_navigation_qa}

\begin{figure}[t]
    \centering
    \includegraphics[width=\linewidth]{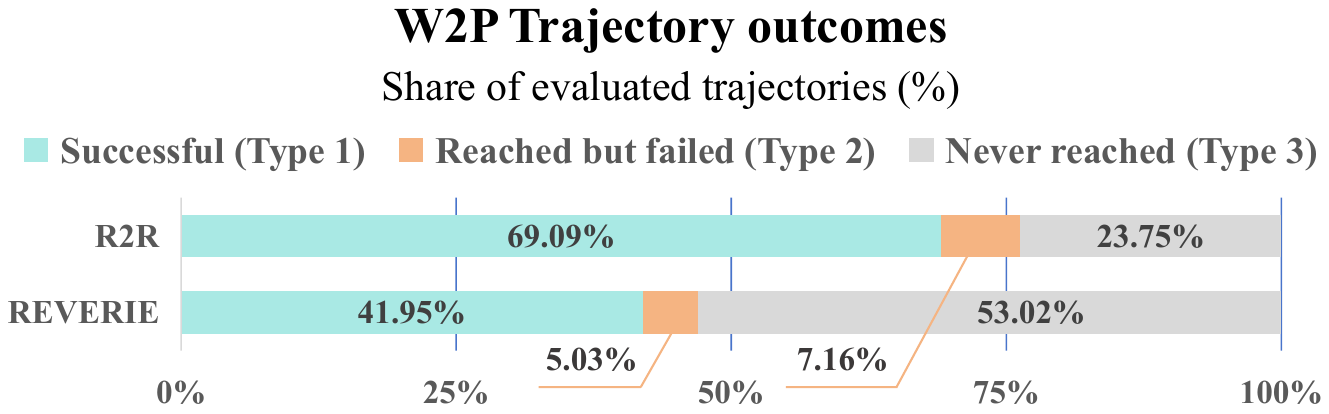}
    \caption{W2P trajectory outcomes on R2R and REVERIE.}
    \label{fig:stopping_comparison}
\end{figure}

\begin{figure}[t]
    \centering
    \includegraphics[width=0.9\linewidth]{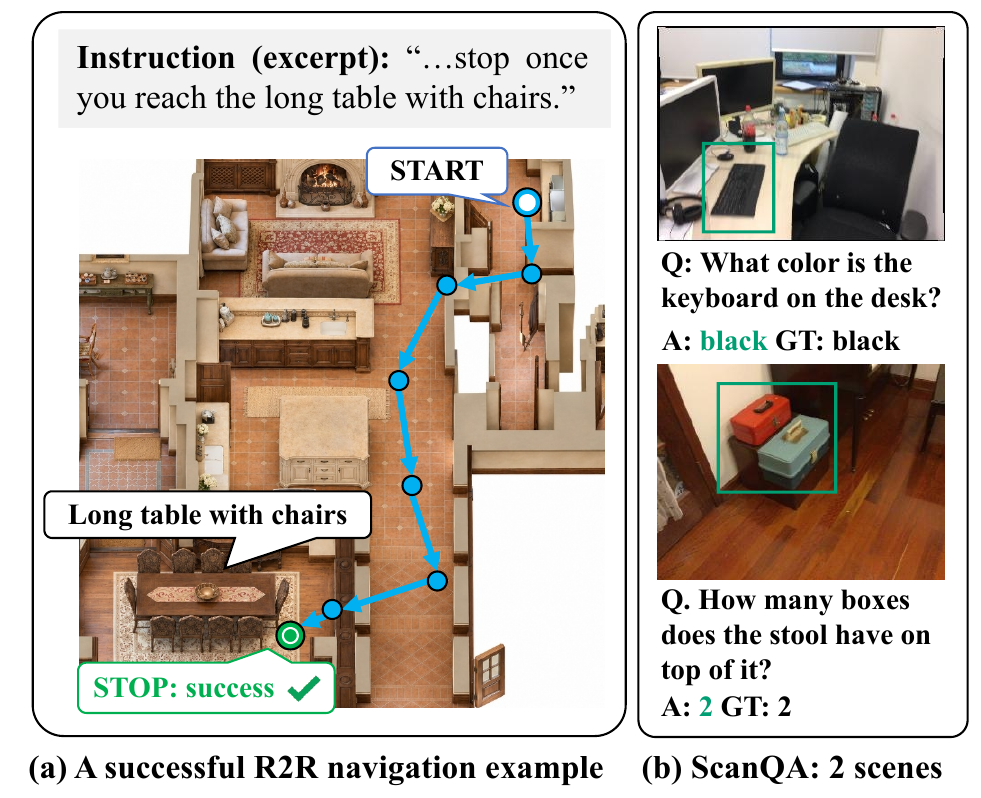}
    \caption{W2P examples on R2R and ScanQA.
    (a) Reaching the long table with chairs.
    (b) Correct answers about object attributes and counts.
    Green boxes mark the queried objects.}
    \label{fig:multitask_results}
\end{figure}

Table~\ref{tab:exp_navigation_qa} summarises the experimental results on four datasets, from which we can see that our W2P approach achieves state-of-the-art performance. These results demonstrate its effectiveness across different navigation requirements. ScanQA performance remains largely stable, suggesting that the multitask model retains its ability to answer questions about 3D scenes. Notably, compared with BEEA, R2R SPL improves from 60 to 63, a relative increase of 5\%. W2P also outperforms BEEA on CVDN and REVERIE, extending the gains to dialogue-guided navigation and navigation toward referred objects.
Comparing Fig.~\ref{fig:stopping_comparison} with
Fig.~\ref{fig:stopping_analysis}(a), W2P increases successful termination and reduces reached-but-failed trajectories on both R2R and REVERIE. These results suggest that task-state modeling and decision fusion help agents recognize valid stopping opportunities and terminate more reliably.
Beyond this stopping comparison, Figure~\ref{fig:multitask_results} presents successful W2P examples in navigation and scene-grounded question answering. These examples complement the stopping comparison by illustrating instruction following and scene understanding within the same multitask framework.


\subsection{Generalization Evaluation}
\label{sec:exp_generalization}

\begin{table*}[t]
    \centering
    \footnotesize
    \caption{EmbodiedBench task success rates (\%). Results from SoTA MLLMs GPT-4o and Claude-3.5-Sonnet are included for reference.}
    \label{tab:exp_embodiedbench}
    \setlength{\tabcolsep}{2pt}
    \renewcommand{\arraystretch}{1.1}
    \begin{tabular*}{\textwidth}{@{\hspace{4pt}\extracolsep{\fill}}l*{12}{c}@{\hspace{4pt}}}
        \toprule
        \textbf{Method}
        & \multicolumn{3}{c}{\textbf{EB-ALFRED}}
        & \multicolumn{3}{c}{\textbf{EB-Habitat}}
        & \multicolumn{3}{c}{\textbf{EB-Navigation}}
        & \multicolumn{3}{c}{\textbf{EB-Manipulation}} \\
        \cmidrule(lr){2-4}
        \cmidrule(lr){5-7}
        \cmidrule(lr){8-10}
        \cmidrule(lr){11-13}
        & \textbf{Base} & \textbf{Complex} & \textbf{Long}
        & \textbf{Base} & \textbf{Complex} & \textbf{Long}
        & \textbf{Base} & \textbf{Complex} & \textbf{Long}
        & \textbf{Base} & \textbf{Complex} & \textbf{Spatial} \\
        \midrule
        GPT-4o~\cite{openai2024gpt4o}
        & 64 & 68 & 54
        & 86 & 56 & 64
        & 55.0 & 58.3 & 55.0
        & 39.6 & 29.2 & 25.0 \\
        Claude-3.5-Sonnet~\cite{anthropic2024claude35sonnet}
        & 72 & 76 & 52
        & 96 & 78 & 58
        & 66.7 & 41.7 & 26.7
        & 37.5 & 29.2 & 22.9 \\
        \midrule
        InternVL2.5-8B~\cite{chen2024internvl25}
        & \textbf{4} & \underline{2} & \underline{0}
        & 36 & 0 & 2
        & \underline{35.0} & 21.7 & 0.0
        & \textbf{8.3} & \underline{6.3} & 10.4 \\
        + BEEA~\cite{gao2025beea}
        & \textbf{4} & \textbf{6} & \textbf{2}
        & \underline{44} & \underline{10} & \underline{6}
        & \textbf{41.6} & \textbf{31.6} & \underline{8.3}
        & \textbf{8.3} & \textbf{8.3} & \underline{12.5} \\
        + \textbf{W2P}
        & \textbf{4} & \textbf{6} & \textbf{2}
        & \textbf{50} & \textbf{12} & \textbf{8}
        & \textbf{41.6} & \underline{26.7} & \textbf{13.3}
        & \textbf{8.3} & \textbf{8.3} & \textbf{14.6} \\
        \bottomrule
    \end{tabular*}
\end{table*}

\begin{figure*}[t]
    \centering
    \includegraphics[width=0.9\textwidth]{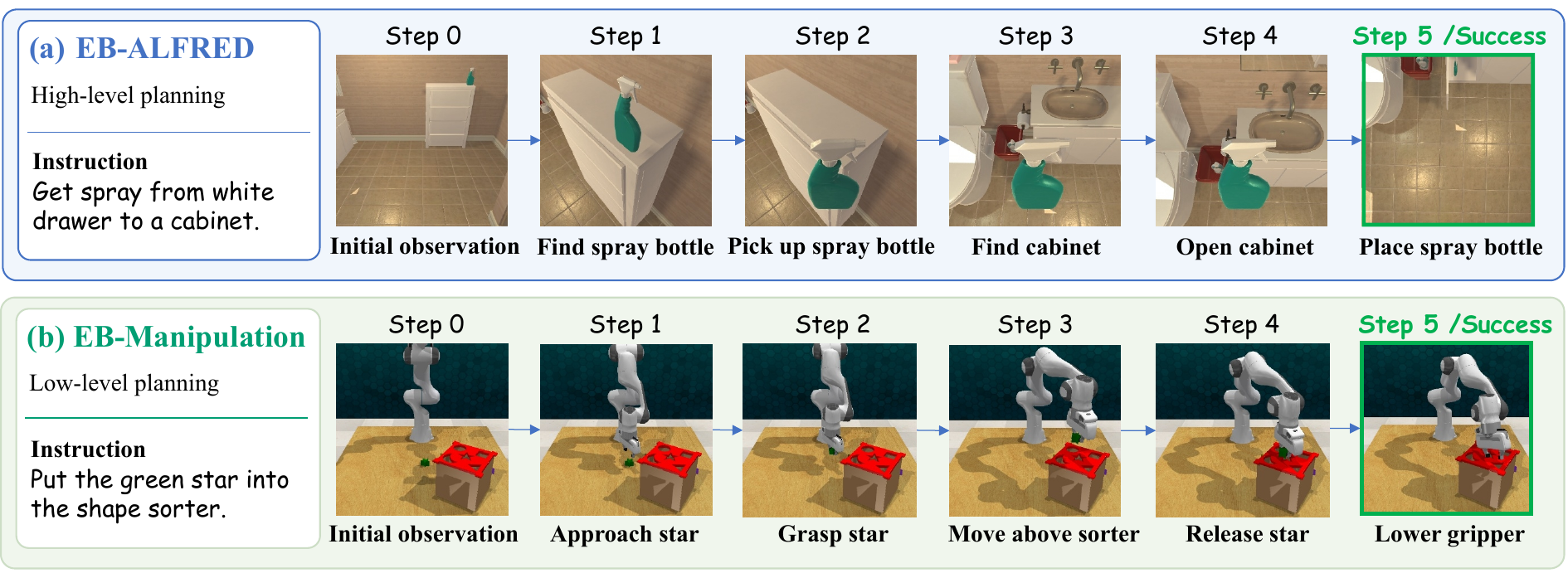}
    \caption{Embodied execution with W2P-enhanced InternVL2.5-8B.}
    \label{fig:embodied_execution}
\end{figure*}

\begin{table}[t]
    \centering
    \footnotesize
    \caption{VSI-Bench results. Numerical answers use Mean Relative Accuracy (MRA) and multiple-choice answers use accuracy. $\dagger$ indicates results on the VSI-Bench (tiny) set.}
    \label{tab:exp_vsibench}
    \setlength{\tabcolsep}{0pt}
    \renewcommand{\arraystretch}{1.1}
    \begin{tabular*}{\columnwidth}{@{\extracolsep{\fill}}l*{8}{c}@{}}
        \toprule
        & \multicolumn{4}{c}{\textbf{Numerical}}
        & \multicolumn{4}{c}{\textbf{Multiple-Choice}} \\
        \cmidrule(lr){2-5}
        \cmidrule(lr){6-9}
        \textbf{Method}
        & \rotatebox{70}{\textbf{Obj.\ Count}}
        & \rotatebox{70}{\textbf{Abs.\ Dist.}}
        & \rotatebox{70}{\textbf{Obj.\ Size}}
        & \rotatebox{70}{\textbf{Room Size}}
        & \rotatebox{70}{\textbf{Rel.\ Dist.}}
        & \rotatebox{70}{\textbf{Rel.\ Dir.}}
        & \rotatebox{70}{\textbf{Route Plan}}
        & \rotatebox{70}{\textbf{Appr.\ Order}} \\
        \midrule
        $^\dagger$Human Level
        & 94.3 & 47.0 & 60.4 & 45.9
        & 94.7 & 95.8 & 95.8 & 100.0 \\
        GPT-4o~\cite{openai2024gpt4o}
        & 46.2 & 5.3 & 43.8 & 38.2
        & 37.0 & 41.3 & 31.5 & 28.5 \\
        Gemini-1.5 Pro~\cite{geminiteam2024gemini15}
        & 56.2 & 30.9 & 64.1 & 43.6
        & 51.3 & 46.3 & 36.0 & 34.6 \\
        \midrule
        InternVL2.5-8B~\cite{chen2024internvl25}
        & 7.0 & 33.4 & 42.4 & \underline{41.3}
        & 38.0 & 39.7 & 25.7 & 36.0 \\
        + BEEA~\cite{gao2025beea}
        & \underline{7.4} & \textbf{34.4}
        & \underline{43.0} & \textbf{43.7}
        & \underline{38.9} & \underline{42.0}
        & \underline{27.3} & \textbf{37.1} \\
        + \textbf{W2P}
        & \textbf{7.6} & \underline{33.9}
        & \textbf{45.5} & \textbf{43.7}
        & \textbf{42.4} & \textbf{42.1}
        & \textbf{31.4} & \underline{36.1} \\
        \bottomrule
    \end{tabular*}
\end{table}

\noindent\textbf{VSI-Bench}. Table~\ref{tab:exp_vsibench} shows that W2P improves over the original backbone across all eight categories and outperforms BEEA in five. Compared with BEEA, route planning improves from 27.3 to 31.4, while absolute distance and appearance order decline slightly.

\noindent\textbf{EmbodiedBench}. Table~\ref{tab:exp_embodiedbench} shows that W2P improves over BEEA on five subsets and matches it on six, with a decline on EB-Navigation Complex. Figure~\ref{fig:embodied_execution} illustrates successful W2P executions in household planning and low-level manipulation. The gap to the proprietary reference models shows that broader embodied competence remains challenging. Taken together, the two benchmarks support the transfer of navigation-acquired capabilities to visual-spatial reasoning and broader embodied tasks without additional training on the target benchmarks.

\subsection{Ablation Study}
\label{sec:exp_ablation}

Table~\ref{tab:exp_ablation} presents a cumulative ablation study in which each variant adds components or a training stage to the preceding configuration.

\textbf{Task-State World Model.}\quad
The +TSWM variant introduces TSWM with a minimal STOP interface that injects the completion-logit margin. It follows Stage~I $\rightarrow$ Stage~III without action-selection learning or additional fusion mechanisms. Performance improves across all three navigation benchmarks. These results demonstrate the effectiveness of modeling and leveraging evolving task state.

\textbf{Dual-Evidence Decision Fusion.}\quad
The +DEDF variant adds action-query-based candidate enhancement and score fusion, adjusting STOP with completion evidence and selectively reinforcing the preferred non-STOP action. Under the same training schedule, all three metrics improve over + TSWM. Such a consistent tendency confirms that integrating completion evidence and action preferences is feasible with the proposed fusion mechanisms.

\textbf{Trajectory-Guided Curriculum Learning.}\quad
The +TGCL variant inserts Stage~II between Stage~I and Stage~III, emphasizing trajectories with intermediate completion states that are subsequently lost. The resulting full W2P model achieves the best performance across all three benchmarks. The above results lend support to the strengths of Stage II as a whole, encompassing its curriculum emphasis and additional training budget.

More results are provided in the supplementary material.

\begin{table}[t]
    \centering
    \footnotesize
    \caption{Cumulative ablation on the local baseline.}
    \label{tab:exp_ablation}
    \setlength{\tabcolsep}{5pt}
    \renewcommand{\arraystretch}{1.15}
    \begin{tabularx}{\linewidth}{
        @{}>{\raggedright\arraybackslash}X|
        >{\centering\arraybackslash}X|
        >{\centering\arraybackslash}X|
        >{\centering\arraybackslash}X@{}
    }
        \toprule
        \textbf{Method} & \textbf{CVDN}
        & \textbf{R2R} & \textbf{REVERIE} \\
        \midrule
        Baseline & 5.82 & 59 & 34.29 \\
        + TSWM & 6.23 & 60 & 36.05 \\
        + DEDF & 6.54 & 62 & 37.21 \\
        + TGCL & \textbf{6.59} & \textbf{63}
        & \textbf{37.81} \\
        \bottomrule
    \end{tabularx}
\end{table}
\section{Conclusion}
We present a task-state-driven framework for reliable embodied decision-making. By formulating task progress as a latent dynamic process conditioned on task instructions, observations, and executed actions, our Task-State World Model tracks task completion and supports termination assessment and action selection. We introduce Dual-Evidence Decision Fusion to combine temporally grounded task-progress evidence with scene-level MLLM semantics, using differentiated fusion strategies for termination and continuation-action decisions. A three-stage training strategy enables stable optimization across semantic evidence extraction, task-state modeling, and decision fusion. Experiments on CVDN, R2R, REVERIE, and ScanQA demonstrate state-of-the-art performance, while evaluations on EmbodiedBench and VSI-Bench verify its generalization.
{
    \small
    \bibliographystyle{ieeenat_fullname}
    \bibliography{main}
}
\end{document}